\documentclass{article} % For LaTeX2e
\usepackage{iclr2027_conference,times}

\usepackage{amsmath,amsfonts,bm}

\def\eqref#1{equation~\ref{#1}}
\def\1{\bm{1}}

\DeclareMathAlphabet{\mathsfit}{\encodingdefault}{\sfdefault}{m}{sl}
\SetMathAlphabet{\mathsfit}{bold}{\encodingdefault}{\sfdefault}{bx}{n}

\usepackage{booktabs}
\usepackage{multirow}
\usepackage{graphicx}
\graphicspath{{figures/}{iclr2027/figures/}}
\makeatletter\def\input@path{{./}{iclr2027/}}\makeatother
\usepackage{xcolor}
\usepackage{flafter}
\usepackage{xspace}
\usepackage[normalem]{ulem}
\usepackage{algorithm}
\usepackage{algpseudocode}
\usepackage{wrapfig}
\usepackage{listings}
\usepackage[most]{tcolorbox}
\usepackage{hyperref}
\usepackage{url}
\newtcblisting{promptbox}[1]{listing only,
  listing options={basicstyle=\ttfamily\scriptsize,breaklines=true,
    breakatwhitespace=true,columns=fullflexible,keepspaces=true},
  enhanced, breakable, colback=black!3, colframe=black!30,
  boxrule=0.4pt, arc=1.5mm, left=5pt, right=5pt, top=4pt, bottom=4pt,
  title={#1}, fonttitle=\footnotesize\bfseries\sffamily,
  coltitle=black, colbacktitle=black!8,
  attach boxed title to top left={yshift=-2.2mm, xshift=3mm},
  boxed title style={colframe=black!30, colback=black!8, arc=1mm,
    boxrule=0.4pt, left=3pt, right=3pt, top=1.5pt, bottom=1.5pt},
  before skip=10pt, after skip=8pt}
\definecolor{consgreen}{HTML}{2E8B57}
\definecolor{consred}{HTML}{CC3333}
\newtcolorbox{casebox}[2][black!8]{enhanced, breakable,
  colback=black!3, colframe=black!30, boxrule=0.4pt, arc=1.5mm,
  left=7pt, right=7pt, top=6pt, bottom=5pt,
  title={#2}, fonttitle=\footnotesize\bfseries\sffamily,
  coltitle=black, colbacktitle=#1,
  attach boxed title to top left={yshift=-2.2mm, xshift=3mm},
  boxed title style={colframe=black!30, colback=#1, arc=1mm,
    boxrule=0.4pt, left=3pt, right=3pt, top=1.5pt, bottom=1.5pt},
  before skip=10pt, after skip=8pt, fontupper=\small}

\usepackage{tikz}
\usetikzlibrary{shapes.callouts}

\newcommand{\ours}{\textsc{Reverb}}

\newcommand{\sd}[1]{{\tiny$\pm$#1}}

\newcommand{\eg}{\hbox{e.g.}\xspace}

\title{Learning Soft Constraints from Reversed and Recoverable Preference Pairs}

\author{Yuetian Mao \\
Technical University of Munich \\
\texttt{yuetian.mao@tum.de}
\And
Chunyang Chen \\
Technical University of Munich \\
\texttt{chun-yang.chen@tum.de}
}

\iclrfinalcopy % Camera-ready version. Comment out to return to the anonymous submission layout.

\begin{document}

\maketitle

\begin{abstract}
Soft constraints shape how a response should be written, asking
for a writing style, a situation to respect, or a scope of content. Unlike hard constraints, they cannot be verified by code, so existing pipelines build preference data for them by asking an LLM judge which response is better. Whether a response follows a soft constraint is a subjective call, so the judge's verdict carries its own biases, and a soft constraint does not always change the response enough to give the judge anything to compare. We present \ours{}, whose principle is to plant, between the two responses of a pair, a difference that is easy to tell apart and to learn from. Reversing one soft constraint into its contrary gives two mirrored prompts, and each response is labeled as preferred under the prompt that produced it. Whether the two responses really separate along the reversed constraint is then verified: an LLM sees only the two responses and must recover the reversed constraint, a test with a known answer, and pairs that fail it are discarded. A single open-weight model runs the whole pipeline and produces 7{,}949 verified pairs. Direct preference optimization (DPO) on this data improves constraint following on two benchmarks by up to 18.4 points on two student models, outperforming every compared baseline, beating the judge-labeled pipeline by up to 12.3 points with fewer pairs, and preserving general abilities across five benchmarks.
\end{abstract}

% =====================================================================
\section{Introduction}
% Style rules: writing_style.md. All example text in Fig. 1 is real
% pipeline data (prompt seed_0008, style constraint).

Large language models are increasingly used through natural-language
instructions, and a real instruction rarely states a task alone. It
attaches constraints, requirements on how the task should be
answered: a summary must stay under 100 words, a cover letter must
sound formal, an explanation must suit a reader with no prior
knowledge. Formally, a constrained instruction is a pair $I=(x,C)$
of a task $x$ and a set of constraints $C=\{c_1,\dots,c_n\}$, and a
response $y$ is expected to satisfy every $c_j$ in addition to
completing $x$. Meeting these constraints is part of completing the
task: a correct answer in the wrong format breaks the program that
consumes it, and a correct answer in the wrong tone loses its reader.
Constraints divide by how their satisfaction can be checked. A
\emph{hard} constraint admits a program that decides whether $y$
satisfies it. Length, format, and keyword requirements are of this
kind. A \emph{soft} constraint admits no such program. Whether a
response keeps a formal tone, suits a novice audience, or stays
within a requested scope is a matter of degree, and it is
settled by subjective judgment rather than by an objective test.

\begin{figure}[t]
\centering
\includegraphics[width=\linewidth]{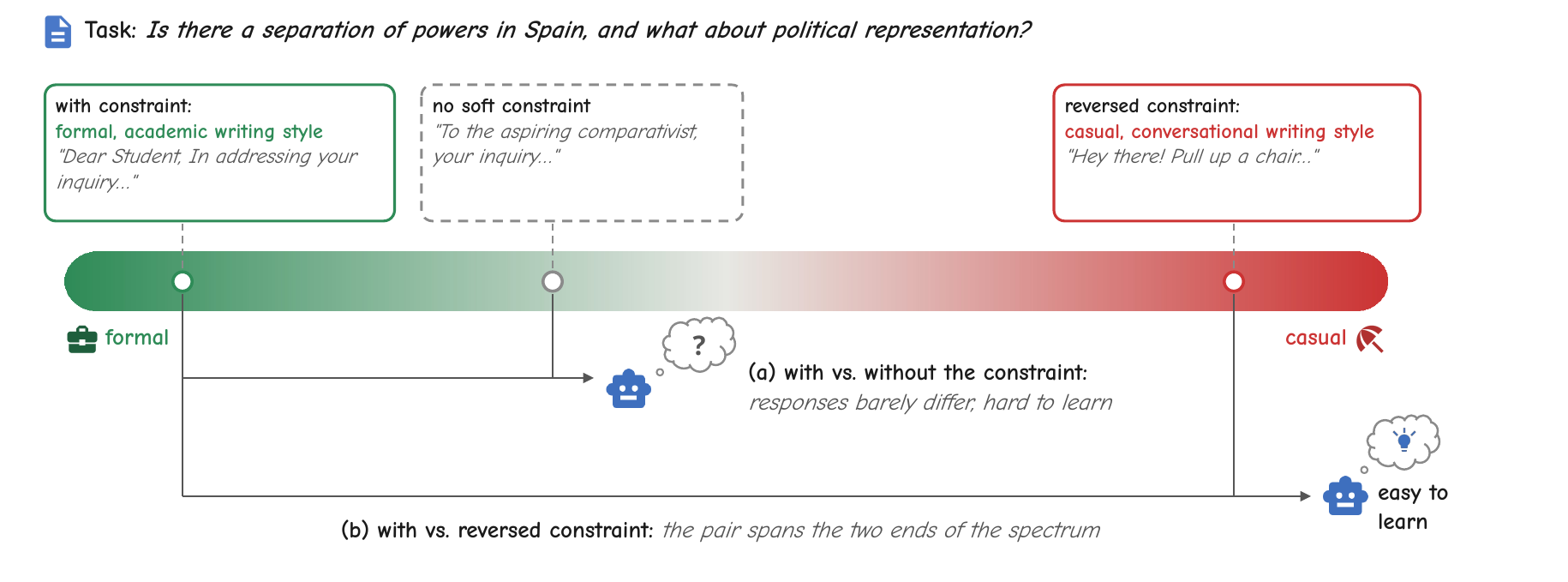}
\caption{One task, answered three
times by the same model: with the soft constraint, without it, and
with the constraint reversed. (a) Existing pipelines pair the first
two. Both are formal, so a judge has nothing to tell apart. (b) We
pair the first and the third. They sit at opposite ends of the
formal--casual axis, so the pair is easy to learn from. Positions on
the axis are illustrative. }
\label{fig:motivating}
\end{figure}

Post-training for constraint following follows this divide. For
hard constraints, a program can check whether a response satisfies
each constraint, so the training labels can be verified by code
\citep{zhou2023ifeval,dong2024autoif}. For soft constraints, no such
program exists, so existing pipelines obtain the labels from an LLM
judge \citep{hou2025stepbystep,sun2024conifer}: shown two responses
to a constrained instruction, the judge picks the one that follows
the constraint better, and its pick becomes the preference label.
This recipe fails on two sides. On the judging side, the verdict can
be wrong. Even when the two responses differ clearly, the judge can
misread them. When it picks the better of two responses, position,
verbosity, and self-preference biases distort the choice, so that
swapping the order of the two candidates can by itself flip the
verdict \citep{zheng2023mtbench,wang2023fair}. When it instead
scores a single response along quality dimensions, the scores are
unstable: the same response receives different ratings across
repeated calls \citep{stureborg2024inconsistent}. And it mistakes
fluency for compliance: when the response that violates the
instruction reads better (\eg, with more polished detail), the judge
often prefers it, with accuracy near or below chance
\citep{zeng2024llmbar}. On the generation side, a soft constraint
does not always change the response enough to be judged. Ask a model
for a formal reply and its default reply is already formal: model
outputs routinely satisfy stylistic and structural constraints that
the instruction never states \citep{qi2024crab}. And when two
responses are sampled independently, the visible differences between
them are often unrelated content variation rather than the
constraint of interest \citep{cheng2025spar}.
Figure~\ref{fig:motivating}(a) shows a real case: with the
constraint removed, the model still opens ``To the aspiring
comparativist,\,\ldots''. The two responses sit at almost the same
point of the formal--casual spectrum, and the judge is left to pick
a winner between two equally formal texts. Whatever it picks, the
pair teaches the model nothing about the constraint. The two sides
fail independently: a better judge still learns nothing from a
constraint that left no mark on the generation side, and a
constraint that does leave a mark is still labeled by a biased
judge. What the two share is that neither error can be detected,
because the judging task has no verifiable answer. Soft constraints
thus lack what hard constraints have, a training signal that can be checked. Narrowing this gap is the goal of this paper.

We present \ours{} (REVErsal with Recoverable Back-translation). Its
principle is to plant, between the two responses of a pair, a
difference that is easy to tell apart and to learn from. Because we
planted it, we know what the difference should be, and that
knowledge does the judge's work twice: it fixes which response is
preferred under which prompt, and it lets us check whether the
planted difference actually shows in the two responses. The Reverse
step plants it. One soft constraint of a prompt is flipped into its
contrary (\eg, formal to casual), the original and the flipped
prompt each generate a response, and each response is the preferred
one under the prompt that produced it. This single construction
answers both sides of the problem. On the generation side, the two
responses are pushed toward opposite ends of the constraint, so the
contrast that a removed constraint fails to produce is now built in.
On the judging side, no verdict is needed, because the label follows
from which prompt produced which response. The Recover step uses the
planted answer to check the pair. Shown only the two responses, the
LLM must name the constraint that separates them. We do not take its
answer on trust. We compare it with the constraint we planted, and
keep the pair only when the two match from both sides, so a reversal
that changed nothing, or a response that ignored its constraint, is
discarded. We instantiate the whole pipeline with one open-weight
model, Qwen3.5-397B. DPO on the data constructed by our method
improves the two student models by 11.9~points on FollowBench and
11.1~points on CFBench on average, measured on each benchmark's
primary metric (defined in \S\ref{sec:setup}), and preserves the
student models' general capabilities.

\noindent Our contributions are:
\begin{itemize}
  \item We propose \ours{}, a data-construction method that fixes
  preference labels by constraint reversal and checks data quality by
  back-translation recovery.
  \item We build a soft-constraint preference dataset of 7{,}949
  pairs, constructed fully automatically by a single open-weight model.
  \item On two student models and two
  soft-constraint benchmarks, DPO on our data beats the judge-labeled pipeline by 8.2~points on FollowBench on average.
\end{itemize}

% =====================================================================

\section{Related Work}
\paragraph{Constraint-following post-training.}
Existing work splits by whether the constraint can be checked by a
program. For hard constraints, IFEval \citep{zhou2023ifeval} defines
verifiable instruction types, AutoIF \citep{dong2024autoif} has the model write the checking
code itself, and VerIF \citep{peng2025verif}
carries the same recipe into reinforcement learning, so every label
can be recomputed. For soft
constraints no checker exists, and existing pipelines fall back on LLM
opinion. Conifer \citep{sun2024conifer} and UltraIF \citep{an2025ultraif}
compose multi-constraint instructions with strong LLMs and rank or filter
the responses with LLM feedback. Suri \citep{pham2024suri} and Crab
\citep{qi2024crab} back-translate constraints from existing texts, making the constraints seen in training denser and more
diverse.
IOPO \citep{zhang2024iopo} builds input-output preference pairs over
complex instructions, and Step-by-Step Mastery \citep{hou2025stepbystep}
removes constraints from an instruction one at a time and lets a judge
pick the winner between the two resulting responses. SPaR
\citep{cheng2025spar} reduces
irrelevant variation between sampled responses by tree-search
refinement, yet a judge still decides every label. RPO
\citep{huang2025rpo} rewrites the constraints that a judge finds violated
in a sampled response into their opposites, so that the response becomes
compliant. The label still rests on judge verdicts, and the
method mainly targets hard constraints. In all of these
pipelines, the label of a soft-constraint preference pair rests on an
LLM judgment that cannot be checked. Our work instead strengthens the
preference signal by active construction: for each soft constraint we
generate one response under the original constraint and one under its
reversal, so the two responses form a pair that contrasts exactly on
that constraint and needs no judge to label, and we filter out the
pairs that are invalid or whose contrast cannot be told apart.
\paragraph{LLM-as-judge reliability.}
A parallel line measures how unreliable that opinion is. LLM judges
favor their own outputs, longer outputs, and whichever response appears
first \citep{zheng2023mtbench}. Swapping candidate order alone can flip
a verdict \citep{wang2023fair}, the same response receives different
scores across repeated calls \citep{stureborg2024inconsistent}, and on
pairs where the instruction-violating response is the better-written
one, evaluator accuracy falls to chance \citep{zeng2024llmbar}.
Proposed remedies strengthen the judge rather than the task: averaging
over swapped orders \citep{wang2023fair}, multi-agent debate
\citep{chan2024chateval,khan2024debate}, panels of diverse judges
\citep{verga2024poll}, and evaluators fine-tuned for rubric-based
grading \citep{kim2024prometheus}. These remedies lower the error
rate, but the verdict remains an opinion: for any single pair, nothing
exists to grade it against, so the residual errors pass into the
training data unnoticed. Our work takes a different route. The judge's
task becomes recovering a constraint we planted, and its answer is graded against that known constraint. 
% Back-translation of
% instructions has been used to mine training data from unlabeled text
% \citep{li2024backtranslation,pham2024suri}; we repurpose it as a
% verifiable quality gate.

% =====================================================================

\section{Method: Reverse and Recover}
\label{sec:method}
\begin{figure}[t]
\centering
\includegraphics[width=\linewidth]{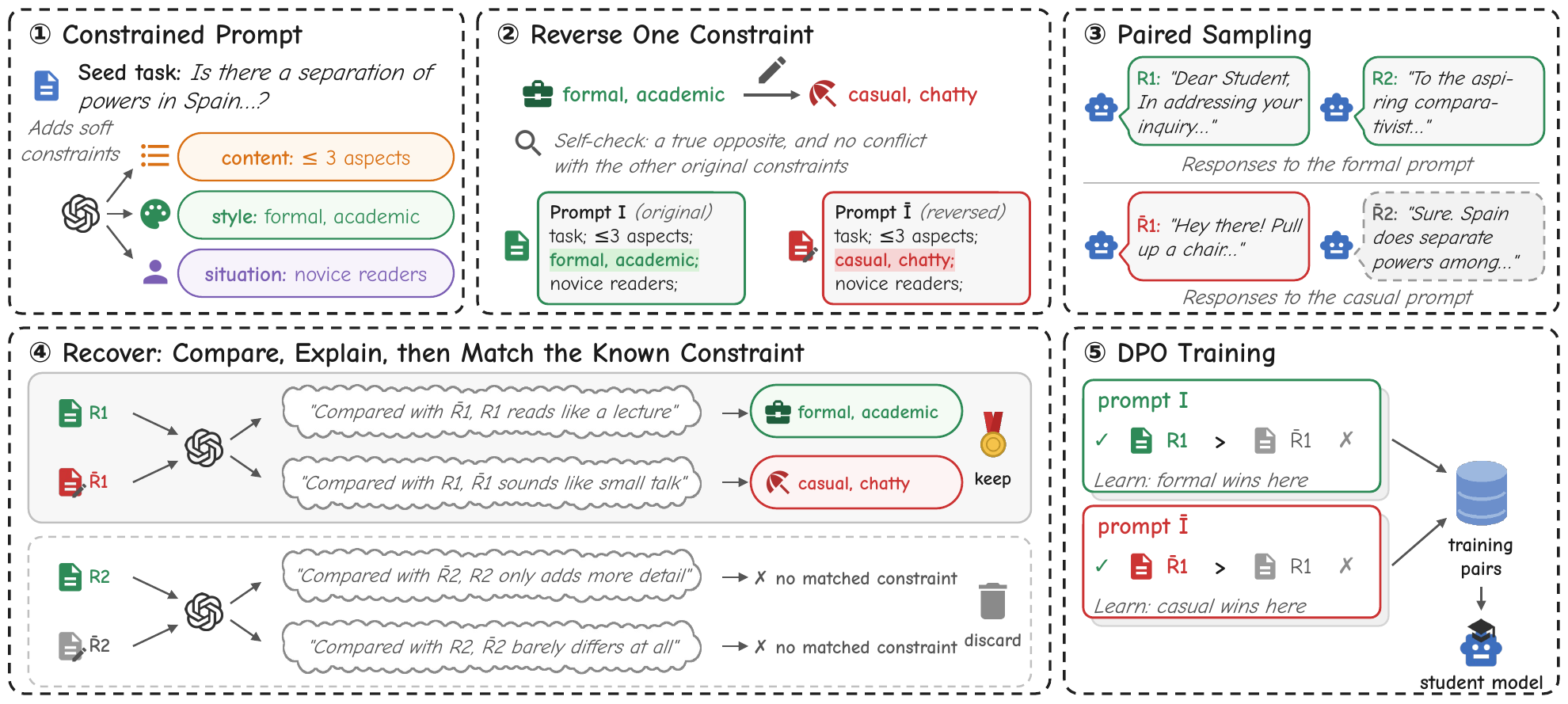}
\caption{\ours{} overview. Preference labels are fixed by construction at the
reversal step. The LLM only gates pair quality by recovering the reversed
constraint from the responses alone.}
\label{fig:pipeline}
\end{figure}

\ours{} builds preference data for soft constraints in five
steps (Figure~\ref{fig:pipeline}). A constrained prompt is
a pair $I=(x,C)$ of a seed task $x$ and soft constraints
$C=\{c_1,\dots,c_n\}$, $1\le n\le5$. Reversing the $i$-th constraint
replaces $c_i$ with its semantic opposite $\bar c_i$ and leaves
everything else unchanged, giving the mirrored prompt $\bar I_i$. A
single model $M$ plays every role in the pipeline: it attaches the
constraints, writes and checks each reversal, generates one response per
side, $R\sim M(\cdot\mid I)$ and $\bar R\sim M(\cdot\mid\bar I_i)$,
and answers the recovery check. Two facts hold
throughout. The preference label of every exported pair is fixed by
which prompt produced which response: under $I$ the chosen response is
$R$, and under $\bar I_i$ it is $\bar R$. And the one place where an LLM does judge, the
recovery check, is graded against the planted pair $(c_i,\bar c_i)$.

\subsection{Constrained prompt construction}
\label{sec:constrain}
The first step builds the pool of constrained prompts that every
later step operates on: it takes plain tasks and attaches soft
constraints to them. Every constrained prompt starts from a seed task,
a plain instruction that states what the response should be about. A soft
constraint only shapes how a task is answered, so it needs such a task
to act on. We take our seeds from the 1{,}500 instruction tasks
released by \citet{hou2025stepbystep}, drawn from Open Assistant
\citep{kopf2023openassistant}, Self-Instruct
\citep{wang2023selfinstruct}, and Super-NaturalInstructions
\citep{wang2022supernatural}. They are a
general-purpose mix of writing, analysis, coding, and factual
questions, each paired with a reference answer. Following
\citet{hou2025stepbystep}, we drop tasks whose reference answers are
shorter than 15 words, since such closed tasks (classification labels
or single entities) leave a soft constraint nothing to shape. This
leaves 967 seeds.
To each seed, $M$ attaches $n\in\{1,\dots,5\}$ soft constraints
progressively, following \citet{hou2025stepbystep}: at each step, $M$
reads the instruction built so far and rewrites it to include one new
constraint of a sampled category, phrased as a natural part of the
instruction (prompts in Appendix~\ref{app:prompts}). We vary $n$ because real prompts carry
different numbers of soft constraints, and following them gets harder
as the count grows. The categories come from FollowBench
\citep{jiang2024followbench}, a benchmark that tests instruction
following under constraints of several types and marks three of them as
soft: a content constraint fixes what the response must cover or focus
on (\eg, ``focus on
practical advice rather than theory''), a style constraint fixes
tone, language complexity, or writing style (\eg, ``use a formal,
academic writing style''), and a situation constraint fixes the
audience, persona, or scenario the response is written for (\eg,
``write for novice readers''). Three independent constraint
combinations per seed yield 2{,}898 constrained prompts, whose 8{,}664
attached constraints (about 3 per prompt on average) are the candidates for
reversal.

\subsection{Reverse: flipping one soft constraint}
\label{sec:reverse}
% float placed early so Algorithm 1 lands on the same page as \S3.3
\begin{algorithm}[!t]
\caption{Paired sampling with a verifiable gate, for one valid flip.}
\label{alg:sampling}
\begin{algorithmic}[1]
\Require mirrored prompts $(I,\bar I_i)$, planted constraints $(c_i,\bar c_i)$, budget $K$
\For{$k=1,\dots,K$}
  \State sample $R^{k}\sim M(\cdot\mid I)$ and $\bar R^{k}\sim M(\cdot\mid\bar I_i)$
  \State $P_k\gets\{(R^{a},\bar R^{b}):\max(a,b)=k\}$, drop length-incomparable pairs, sort by comparability
  \For{$(R,\bar R)\in P_k$}
    \If{$\mathrm{recover}(R,\bar R)=c_i$ \textbf{and} $\mathrm{recover}(\bar R,R)=\bar c_i$}
      \State \Return the accepted pair $(R,\bar R)$
    \EndIf
  \EndFor
\EndFor
\State \Return no pair, abandon the flip
\end{algorithmic}
\end{algorithm}
The Reverse step turns one prompt into a pair of prompts that
ask for the same task in two opposite ways: it picks one soft
constraint and replaces it with its opposite, keeping everything else
fixed. Formally, given a constrained prompt $I=(x,C)$ with
$C=\{c_1,\dots,c_n\}$, reversing the $i$-th constraint produces the
mirrored prompt $\bar I_i=(x,\,C\setminus\{c_i\}\cup\{\bar c_i\})$,
where $\bar c_i$ is a semantic opposite of $c_i$ written by $M$. The
seed task and the other $n-1$ constraints are copied verbatim, so $I$
and $\bar I_i$ differ in exactly one requirement, and a prompt with $n$
constraints yields up to $n$ mirrored pairs.

What counts as a semantic opposite decides whether the reversal
produces a learnable contrast, so we fix it with three requirements. First, $\bar c_i$ must be a genuine
opposite of $c_i$, not a paraphrase and not a bare negation. In
linguistic terms, we require a contrary of $c_i$, the other end of the
same dimension, rather than a contradictory, which merely negates it
\citep{cruse1986lexical,horn1989natural}. Take ``use a formal,
academic writing style''. A paraphrase restates the same requirement in
other words, such as ``use scholarly language'', so the two prompts
still ask for the same thing. A bare negation is the contradictory: it
forbids the original requirement without saying what should hold
instead, such as ``do not write formally'', so generation has no target
to follow and the sampled responses drift apart in no particular
direction. A genuine opposite is the contrary: it states the other end
of the dimension that $c_i$ fixes as a positive requirement, here
``use a casual, conversational writing style''. Second, $\bar c_i$ must stay
compatible with the rest of the prompt. Flipping ``keep an optimistic
tone'' into ``keep a bleak, pessimistic tone'' is a valid contrary, but
it is rejected when another constraint of the same prompt asks the
response to end with encouraging advice. Third, $\bar c_i$ must be phrased
like $c_i$, with similar wording and length, so that the requirement it
carries is the only thing the reversal changes. Flipping the formal
constraint into ``adopt a relaxed voice, keep sentences short, and feel
free to joke'' does point to the casual end, but it is longer and more
specific than the original, and the responses could then differ because
of that extra detail rather than because of the reversed meaning.
The last two requirements are
checked at this step. In the same call that writes $\bar c_i$, $M$
flags flips that conflict with the remaining constraints, and a
string-level check verifies that the untouched constraints still appear
verbatim in $\bar I_i$, so the flip changed one requirement and
nothing else. Together these drop 14\% of the candidates, leaving
7{,}470 of 8{,}664. The first requirement is different. At
this step, the definition above can only guide $M$ in writing the flip.
Whether the flip is a genuine opposite in effect shows only in the
responses it later produces, so we defer its verification to the
subsequent steps.

Reversing one constraint at a time keeps the contrast
attributable. The two responses of a mirrored pair are pushed apart
along the single dimension of $c_i$, so the pair teaches a model about
exactly that constraint. Had we flipped several constraints at once,
the responses would differ in several ways and the preference signal
would spread over all of them. Editing one factor per example is what
ties an observed difference to its cause, the same principle behind
counterfactually augmented data and contrast sets
\citep{kaushik2020learning,gardner2020evaluating}. A mirrored pair also fixes the
training labels without any judging. Under $I$, the chosen response is
$R$, the one generated to follow $c_i$, and the rejected one is
$\bar R$. Under $\bar I_i$, the two swap roles. This assignment is
correct only if $R$ is actually written in the way $c_i$ asks and
$\bar R$ in the way $\bar c_i$ asks. Generation can miss a constraint,
so the condition does not always hold. The reversal step thus leaves
exactly two things unverified, and both are visible only in the
responses: whether $\bar c_i$ opposes $c_i$ in effect, and whether each
response follows its own constraint. One downstream test covers both.
The next two steps sample candidate pairs and keep one only when its
two responses differ in precisely the way $(c_i,\bar c_i)$
prescribes.

\subsection{Recover: a back-translation check with a known answer}
\label{sec:recover}
This step does the verification that the earlier steps deferred,
and it is the core design of \ours{}. Two things remain unverified
after the reversal: (1)~\emph{whether the flip is a genuine opposite
in effect}, and (2)~\emph{whether each response follows its own
constraint}. Asking an LLM directly
whether a response satisfies a soft constraint cannot settle either
question, because that question has no checkable answer, and wrong
verdicts would enter the training data invisibly, which is the failure
this paper sets out to avoid. Our idea is to make the judgment
gradable instead. The constraint difference between the two mirrored
prompts was planted by us, so we can ask $M$ to recover it from the
two responses alone and grade its answer against what we planted. A
pair is kept only when this recovery succeeds. Failed candidates are
discarded, and fresh responses are sampled in their place. The third
and fourth stages of Figure~\ref{fig:pipeline}, paired sampling and
recover, form a single loop, and we
describe them together.

The sampling side is plain. For each valid flip, $M$ generates
responses for the two prompts, one response per side
in each round, and every original-side and reversed-side response can
form a candidate pair $(R,\bar R)$. The check then decides whether a
candidate is kept by asking $M$ to recover the planted constraints
from the responses alone. It runs in two calls. In the first, $M$ sees only the
two responses, is told that their prompts differ in exactly one soft
constraint of the three kinds of \S\ref{sec:constrain}, and states in
one sentence the constraint that the first response follows and the
second does not. The prompts and the constraints stay hidden, so
nothing in the input hints at the expected answer. In the second call,
$M$ matches that sentence against a shuffled list of candidates holding
the target constraint, the untouched constraints of the same prompt,
two constraints drawn from other prompts, and a none-of-the-above
option. The probability that the matcher puts on its choice is kept as
a confidence score. Splitting description from matching keeps $M$
blind and its answer checkable: it cannot be steered toward the
planted constraint, and whatever it writes is graded against
candidates we control. The check runs in both directions,
where the order states which response $M$ reads as Response A.
Shown $(R,\bar R)$, so that $R$ comes first, $M$
must recover $c_i$, the constraint the first response follows. With the order swapped to $(\bar R,R)$,
it must recover $\bar c_i$. A pair is accepted only when both directions
succeed, and the second direction runs only after the first one hits.

The sampling loop feeds this check on demand
(Algorithm~\ref{alg:sampling}). In round $k$, $M$ generates one fresh
response on each side. Every pairing of an original-side and a
reversed-side response that involves a new sample becomes a candidate.
Candidates whose lengths differ by a factor of more than 1.5 are
dropped before judging, since a large length gap draws the
comparison toward length itself and feeds the known length bias of
preference training \citep{park2024length}. The
remaining candidates are checked in order of length comparability, and
the first accepted pair settles the flip. A flip with no accepted pair
after $K{=}5$ rounds is abandoned. About half of the flips settle in the first round, and
the loop costs 5.3 generations per flip on average, roughly half of
the $2K{=}10$ worst case.

\textbf{Key property.} This one check covers both questions left open by the Reverse step
(\S\ref{sec:reverse}).  If the flip is not a genuine opposite, or a response ignores its constraint, there is no planted difference to
recover, and the pair is discarded. An accepted pair's two responses
separate along the planted constraint, in the same direction as the
labels. That is what
preference learning needs, because a preference label makes a
relative claim only: it says one response is better than the other,
and between two responses that separate along $c_i$, the one
closer to $c_i$ is indeed the better answer.

\subsection{Pair export and DPO fine-tuning}
\label{sec:export}
The last step turns accepted pairs into training examples,
each a prompt
with a chosen and a rejected response. Every accepted flip yields one example under its reversed
prompt: given $\bar I_i$, the chosen response is $\bar R$ and the
rejected one is $R$. For the original prompt we export a single
example even when several of its flips are accepted, so that no prompt
appears in the data twice. Among the accepted flips of $I$ we pick the
one whose recovery had the highest matcher confidence, breaking ties
toward the closest
response lengths, and export its
$R$ as chosen and $\bar R$ as rejected. A source prompt with $n$
accepted flips thus contributes $n{+}1$ examples. Our run yields
5{,}373 accepted flips across 2{,}576 of the 2{,}898 source
prompts, 7{,}949 examples in total. The original-prompt examples reuse responses that the pipeline has
already generated and verified, so they add training data at no extra
generation cost.

Tracking the data through the pipeline, the self-check of
\S\ref{sec:reverse} keeps 7{,}470 valid flips out of the 8{,}664
candidate constraints, and the back-translation check of
\S\ref{sec:recover} accepts 5{,}373 of them, so 28\% of the valid
flips are discarded before export. Every pair that reaches the
training data has therefore passed a check with a known answer.

We train on the exported pairs with direct preference
optimization \citep[DPO;][]{rafailov2023dpo}. DPO takes a prompt $x$
with a chosen response $y_w$ and a rejected response $y_l$ and raises
the likelihood margin between them relative to a frozen reference
model $\pi_{\mathrm{ref}}$, minimizing
\begin{equation}
\mathcal{L}_{\mathrm{DPO}}=-\,\mathbb{E}_{(x,y_w,y_l)}\!\left[\log\sigma\!\left(\beta\log\frac{\pi_\theta(y_w\mid x)}{\pi_{\mathrm{ref}}(y_w\mid x)}-\beta\log\frac{\pi_\theta(y_l\mid x)}{\pi_{\mathrm{ref}}(y_l\mid x)}\right)\right],
\end{equation}
where $\sigma$ is the logistic function and $\beta$ controls how far
the trained model $\pi_\theta$ may move from the reference. DPO suits our data
well: it learns directly from binary pairs with fixed labels, exactly
what the pipeline produces.

% =====================================================================

\section{Experimental Setup}
\label{sec:setup}
\textbf{Pipeline implementation.} Every role of the pipeline,
attaching constraints, writing and checking the reversals, generating
responses, and running the recovery check, is played by
Qwen3.5-397B-A17B \citep{qwen2026qwen35}, an open-weight
mixture-of-experts model served locally with vLLM
\citep{kwon2023vllm} in FP8 precision. The whole dataset is produced without any closed-source API.

\textbf{Students and training.} We train two student models,
Qwen3.5-9B and Llama-3.1-8B-Instruct
\citep{dubey2024llama3}. The first shares its family with
the data-generating model while the second does not, which tests
whether the data transfers across model families. Both student models are
trained with LoRA \citep{hu2022lora} and the DPO objective of
\S\ref{sec:export} for 3
epochs at learning rate $5{\times}10^{-6}$ with $\beta{=}0.1$,
on one NVIDIA H200 GPU (about 15 hours per run for Qwen3.5-9B and 6
for Llama-3.1-8B). Every
dataset in our experiments is trained with this identical recipe, and
every trained setting is run with three random seeds, for which we
report the mean and standard deviation.

\textbf{Baselines.} We compare six settings on each student model.
\emph{Base} is the untrained student model. \emph{SFT} fine-tunes the
student model on the chosen responses of our pairs, which tests whether the
gains come from the preference contrast or from simply imitating
verified responses. \emph{SbSM} reproduces the judge-labeled paradigm
of \citet{hou2025stepbystep} on the same constrained prompts with the
same generator. For each prompt, one constraint is removed, the
generator answers both the full and the weakened prompt, and an LLM
judge reads the two responses and declares the one that serves the
full instruction better the winner. The winner becomes the chosen
response no matter which prompt produced it, so the response to the
weakened prompt can be preferred over the response to the full one.
\emph{RPO-inspired} carries the reversal idea of RPO
\citep{huang2025rpo}, which mainly targets hard constraints, over to
judge-labeled soft-constraint data. It takes all 7{,}470 valid flips of \S\ref{sec:reverse},
lets an LLM judge compare the original-side and the reversed-side
response against the original prompt, and trains on the original
prompt with the preferred response as chosen. It therefore differs
from \ours{} in two ways at once: its labels come from a judge instead
of the recovery check, and it trains on original-prompt examples
only. \emph{Crab-SFT} follows the constraint back-translation of Crab
\citep{qi2024crab}. From 7{,}551 instruction-response examples of
the same prompt pool and generator, constraints are back-translated
from each response, verified and repaired by the generator, and
supplemented with programmatic word-count and keyword constraints.
\emph{\ours{}} trains on the 7{,}949
pairs of \S\ref{sec:export}.

\textbf{Benchmarks and judging.} We evaluate constraint
following on two benchmarks. FollowBench
\citep{jiang2024followbench} organizes instructions into five
difficulty levels, where a level-$k$ instruction carries $k$ added
constraints. We use its LLM-judged subset of 470 prompts (FB-all)
together with the 285 prompts whose constraints are of the content,
situation, and style kinds (FB-soft). We report two rates. Under the hard
satisfaction rate (HSR), an instruction counts as satisfied only when
every one of its constraints is followed. The soft satisfaction rate
(SSR) instead grades constraints one by one and reports the fraction
of satisfied constraints. Both are averaged over the five levels. CFBench \citep{zhang2024cfbench} contains
1{,}000 instructions whose constraints are annotated as
primary or secondary needs, and also probes how the data transfers
across languages, since our training pairs are entirely in English.
It reports three rates. The constraint satisfaction rate (CSR) is the
fraction of satisfied constraints, averaged over instructions. The
instruction satisfaction rate (ISR) is the fraction of instructions
whose constraints are all satisfied. The priority satisfaction rate
(PSR) counts an instruction as satisfied when its primary needs are
all met and its secondary needs are mostly met, following the
benchmark's official scoring rule. Both benchmarks score responses
with an LLM judge, for which we use Claude Sonnet 4.6 with the
official judging prompts. This is the native evaluation protocol
of both benchmarks. To reduce the influence of a single judge model's
bias, Appendix~\ref{app:judge} additionally rescores the Base, SFT,
SbSM, and \ours{} responses with a different judge. To further validate the judge,
two annotators, each with over three years of experience using AI
systems and familiar with prompt writing and evaluation, re-judged a
blind random sample of 50 judged responses covering all compared
systems (141 constraint-level verdicts) and agreed with the judge on
92.2\% of them, with disagreements resolved by discussion.

% =====================================================================

\section{Results and Analysis}
\label{sec:results}

\subsection{Main Results}
\label{sec:main-results}
\begin{table}[t]
\caption{Main results on constraint following (\%). Trained settings
report the mean and standard deviation over three training seeds.}
\label{tab:main}
\centering\footnotesize
\setlength{\tabcolsep}{2pt}
\begin{tabular*}{\linewidth}{@{\extracolsep{\fill}}llccccccc@{}}
\toprule
 & & \multicolumn{2}{c}{FB-all} & \multicolumn{2}{c}{FB-soft} & \multicolumn{3}{c}{CFBench} \\
\cmidrule(lr){3-4}\cmidrule(lr){5-6}\cmidrule(lr){7-9}
Model & Method & HSR & SSR & HSR & SSR & CSR & ISR & PSR \\
\midrule
\multirow{6}{*}{Qwen3.5-9B}
 & Base & 73.8 & 90.2 & 82.5 & 93.6 & 78.8 & 43.6 & 56.0 \\
 & SFT & 76.3\sd{0.7} & 90.5\sd{0.3} & 86.7\sd{1.6} & 95.0\sd{0.8} & 79.4\sd{0.6} & 44.3\sd{1.0} & 57.5\sd{0.4} \\
 & SbSM & 76.7\sd{1.2} & 90.7\sd{0.6} & 84.7\sd{1.2} & 94.0\sd{0.6} & 79.8\sd{0.5} & 45.7\sd{0.6} & 58.2\sd{0.6} \\
 & RPO-inspired & 77.2\sd{0.8} & 91.0\sd{0.2} & 86.0\sd{0.9} & 94.7\sd{0.4} & 79.9\sd{0.2} & 45.7\sd{0.7} & 57.4\sd{0.5} \\
 & Crab-SFT & 73.0\sd{0.8} & 88.9\sd{0.4} & 84.8\sd{2.3} & 94.4\sd{0.6} & 67.8\sd{0.5} & 31.6\sd{1.5} & 43.1\sd{1.1} \\
 & \ours{} & \textbf{81.0}\sd{1.3} & \textbf{92.8}\sd{0.5} & \textbf{88.9}\sd{0.9} & \textbf{96.1}\sd{0.2} & \textbf{80.6}\sd{0.3} & \textbf{47.2}\sd{1.2} & \textbf{59.8}\sd{1.0} \\
\midrule
\multirow{6}{*}{Llama-3.1-8B}
 & Base & 57.2 & 81.3 & 65.6 & 84.6 & 53.2 & 13.1 & 20.8 \\
 & SFT & 66.6\sd{1.2} & 85.1\sd{1.3} & 75.4\sd{1.6} & 89.4\sd{1.3} & 59.8\sd{0.6} & 18.9\sd{0.6} & 28.2\sd{0.2} \\
 & SbSM & 63.1\sd{0.5} & 84.5\sd{0.4} & 70.8\sd{1.3} & 87.9\sd{0.5} & 58.6\sd{0.7} & 17.1\sd{0.7} & 26.9\sd{0.8} \\
 & RPO-inspired & 65.9\sd{1.9} & 86.5\sd{0.6} & 73.8\sd{1.5} & 89.1\sd{0.6} & 63.3\sd{0.3} & 20.7\sd{0.5} & 31.6\sd{0.3} \\
 & Crab-SFT & 61.4\sd{2.4} & 82.6\sd{0.9} & 72.0\sd{2.1} & 88.3\sd{0.5} & 50.3\sd{0.2} & 12.7\sd{0.4} & 20.6\sd{0.5} \\
 & \ours{} & \textbf{73.4}\sd{1.1} & \textbf{89.5}\sd{0.8} & \textbf{83.0}\sd{1.1} & \textbf{93.3}\sd{0.7} & \textbf{67.0}\sd{0.6} & \textbf{27.3}\sd{1.0} & \textbf{39.2}\sd{1.8} \\
\bottomrule
\end{tabular*}
\end{table}

\textbf{\ours{} delivers the largest gains of all methods on
both student models.} As shown in Table~\ref{tab:main}, \ours{}
improves every metric of both benchmarks on both student models, and its
mean score is the highest of the five trained methods on every single
metric. On Qwen3.5-9B, FB-soft HSR rises
from 82.5 to 88.9 and PSR from 56.0 to 59.8. On Llama-3.1-8B, FB-soft
HSR rises from 65.6 to 83.0 and PSR from 20.8 to 39.2. Although our
pairs are built around soft constraints, the gains carry over to
FB-all, whose instructions also contain hard constraints: \ours{}
adds 7.2 HSR points there on Qwen and 16.2 on Llama, again the
largest margins in the table.

\textbf{\ours{} improves a strong base model, and improves a
weak one far more.} The two student models start from very different places. Qwen3.5-9B
already follows constraints well, its base scores are high on both
benchmarks, and headroom is accordingly small, yet \ours{} still
buys 6.4 points of FB-soft HSR and 3.8 of PSR on top of it.
Llama-3.1-8B starts clearly below Qwen on every metric, and for such
a model the sharp contrast in our mirrored pairs pays off most. Its
FB-soft HSR gains 17.4 points and its PSR 18.4, and \ours{} leads the other four trained
methods on all metrics.

\textbf{Why \ours{} outperforms the baselines.} The two
baselines improve the base by similar and modest amounts on most
metrics. SbSM builds a pair by removing one soft constraint from the
prompt, answering both the full and the weakened prompt, and letting
a judge pick the response that serves the full instruction better.
Such pairs do teach some soft-constraint following. But the judge is
free to prefer the response that was generated without the
constraint, and it tends to do so exactly when the constraint shifts
the response too little to tell the two apart, so a share of its
pairs carries a vague or reversed lesson. SFT trains on the chosen
halves of our pairs as separate examples: the response to the
original prompt and the response to the reversed prompt each appear
under their own prompt. Every one of these responses has passed the
recovery check, so SFT imitates verified compliant behavior under
the original constraints and their opposites alike, and this
verified, constraint-dense supervision is enough to match the
judge-labeled pairs. What neither baseline provides is a trustworthy
contrast, the difference between a response that follows a
constraint and one that follows its opposite, under the same prompt.
\ours{} trains on both sides of that verified contrast, and that is
where its consistent extra margin comes from. RPO-inspired starts from
the same valid flips as \ours{} but lets a judge assign each label, and
the judge prefers the reversed-side response in 12\% of the pairs.
Such a choice is not necessarily wrong, since generation can miss its
constraint, but picking a winner does not establish that the two
responses contrast along the intended constraint, so an ambiguous pair
still enters training. Crab-SFT lags behind, as the hidden constraints it back-translates from the responses are not accurate enough.

\subsection{Ablation Study}
\label{sec:ablation}

\begin{table}[t]
\caption{Component ablation (\%, mean and standard deviation over three
seeds). \emph{w/o recovery} trains on reversal pairs without the
recovery check, \emph{Removal+Recovery} applies the recovery check to
constraint-removal pairs.}
\label{tab:ablation}
\centering\footnotesize
\setlength{\tabcolsep}{2pt}
\begin{tabular*}{\linewidth}{@{\extracolsep{\fill}}llccccccc@{}}
\toprule
 & & \multicolumn{2}{c}{FB-all} & \multicolumn{2}{c}{FB-soft} & \multicolumn{3}{c}{CFBench} \\
\cmidrule(lr){3-4}\cmidrule(lr){5-6}\cmidrule(lr){7-9}
Model & Method & HSR & SSR & HSR & SSR & CSR & ISR & PSR \\
\midrule
\multirow{3}{*}{Qwen3.5-9B}
 & Removal+Recovery & 79.5\sd{0.7} & 92.4\sd{0.4} & \textbf{89.0}\sd{0.5} & \textbf{96.4}\sd{0.5} & 80.5\sd{0.3} & 46.5\sd{0.8} & 59.5\sd{0.9} \\
 & w/o recovery & 79.9\sd{0.5} & 91.3\sd{0.3} & 88.1\sd{1.4} & 95.6\sd{0.7} & 79.9\sd{0.3} & 46.8\sd{0.6} & 59.0\sd{0.9} \\
 & \ours{} & \textbf{81.0}\sd{1.3} & \textbf{92.8}\sd{0.5} & 88.9\sd{0.9} & 96.1\sd{0.2} & \textbf{80.6}\sd{0.3} & \textbf{47.2}\sd{1.2} & \textbf{59.8}\sd{1.0} \\
\midrule
\multirow{3}{*}{Llama-3.1-8B}
 & Removal+Recovery & 72.1\sd{0.9} & 88.3\sd{0.7} & 80.4\sd{1.6} & 92.8\sd{1.0} & 63.9\sd{0.6} & 22.0\sd{0.7} & 32.8\sd{0.7} \\
 & w/o recovery & 70.5\sd{1.3} & 86.8\sd{0.8} & 80.7\sd{1.3} & 91.0\sd{0.9} & 65.9\sd{0.5} & 24.4\sd{0.5} & 35.9\sd{0.9} \\
 & \ours{} & \textbf{73.4}\sd{1.1} & \textbf{89.5}\sd{0.8} & \textbf{83.0}\sd{1.1} & \textbf{93.3}\sd{0.7} & \textbf{67.0}\sd{0.6} & \textbf{27.3}\sd{1.0} & \textbf{39.2}\sd{1.8} \\
\bottomrule
\end{tabular*}
\end{table}

\textbf{Setup.} Table~\ref{tab:ablation} separates the two
components of \ours{}. \emph{w/o recovery} keeps the reversal and drops
the check: it trains on a random sample of reversal pairs drawn from
both the flips that passed recovery and those that failed it, 27\% of
which failed. \emph{Removal+Recovery} keeps the check and drops the
reversal: starting from the SbSM setting, it replaces the judge
verdict with our recovery check, run in one direction since there is
no reversed constraint, and accepts a pair only when the recovered
constraint matches the removed one.

\textbf{Both reversal and recovery contribute to the gains.}
Removing the recovery check lowers every metric on both student
models, by 1.1 to 3.3 points on Llama-3.1-8B and by 0.4 to 1.5 points
on Qwen3.5-9B. Replacing reversal with removal lowers every metric on
Llama-3.1-8B, most of all on CFBench (PSR from 39.2 to 32.8, ISR from
27.3 to 22.0), while on Qwen3.5-9B Removal+Recovery stays close to
\ours{}.

\textbf{Reversal makes verified pairs cheaper to obtain.} The two
constructions differ sharply in how often a pair passes the recovery
check. Reversal pushes the two responses toward opposite ends of the
constraint, and 72\% of the valid flips yield an accepted pair.
Removal often leaves the response unchanged along the removed
constraint, and only 40\% of the removals yield one. Reversal thus
needs far fewer candidates for the same amount of verified data.

\subsection{A Closer Look at the Preference Data}
\label{sec:analysis}

\textbf{More than a third of SbSM's preference labels prefer
the response that ignores the constraint.} The SbSM reproduction lets
a judge pick the winner between a response to the full prompt and a
response to the prompt with one soft constraint removed. Of its
8{,}520 pairs, 3{,}339 (39\%) chose the response generated without
the constraint, and for another 128 (1.5\%) the judge declared no
preference between the two, in which case the protocol falls back to
the full-prompt response as the default winner. A weak-side win is
not necessarily an error, since the weakened prompt can produce the
genuinely better response. But it often points at a problem one step
earlier. If adding a constraint does not make the response that
honors it preferable, the constraint itself was likely written too
vaguely to steer the response, and the judge-labeled pipeline has no
stage that assesses constraint quality or catches such cases, so
these unmeasurable judgment calls flow straight into 39\% of the
labels. The same observation explains why \ours{} checks the flipped
constraint so many times. The reversal is screened at construction
time in \S\ref{sec:reverse}, and a pair enters training only after
the recovery check of \S\ref{sec:recover} confirms that the
constraint difference is visible in the responses, so a vague or
ineffective constraint is discarded instead of silently turning into
a label.

% float placed early so Table 3 lands on the same page as Sec 5.4
\begin{table}[!t]
\caption{General-capability results (\%, MT-Bench scored from
1 to 10).}
\label{tab:general}
\centering\small
\begin{tabular*}{\linewidth}{@{\extracolsep{\fill}}llccccc@{}}
\toprule
Model & Method & MMLU & GSM8K & HumanEval & AlpacaEval & MT-Bench \\
\midrule
\multirow{2}{*}{Qwen3.5-9B}
 & Base & 78.6 & \textbf{87.6} & \textbf{71.3} & 77.1 & 7.75 \\
 & \ours{} & \textbf{78.8} & 87.1 & 68.3 & \textbf{78.0} & \textbf{7.96} \\
\midrule
\multirow{2}{*}{Llama-3.1-8B}
 & Base & \textbf{68.3} & 70.9 & 62.2 & 29.2 & \textbf{6.08} \\
 & \ours{} & 67.8 & \textbf{71.2} & \textbf{62.8} & \textbf{43.4} & 6.02 \\
\bottomrule
\end{tabular*}
\end{table}

\textbf{The recovery check rejects the pairs that carry no
signal, at a stable rate.} The check accepts 5{,}373 of the 7{,}470
valid flips (72\%). The acceptance rate is flat in the number of
constraints on the prompt, 71.2\% for single-constraint prompts and
72.2\% for five-constraint prompts. Across constraint kinds the spread is wider. Content
flips pass at 76.5\% and style flips at 70.6\%, while situation
flips pass at 67.4\%, matching the intuition that a changed
situation often leaves the surface of the response nearly unchanged.
Of the roughly 2{,}100 rejected flips, 868 never produced a
length-comparable candidate pair within the sampling budget, and the
rest were judged but never recovered, meaning their two responses
did not separate along the planted constraint.

\textbf{A human audit of the accepted pairs.} The same
annotators audited 50 randomly sampled accepted pairs. In all 50, the
response generated under the original prompt was judged closer to the
original constraint than its counterpart, so the label direction held
in every audited pair, and in 49 of the 50 the reversed constraint
was judged a genuine opposite of the original.

\subsection{Generalization}
\label{sec:general}

Preference training that targets one narrow skill can tax the
rest of the model, so we check the general abilities of the trained
student models on five benchmarks. MMLU \citep{hendrycks2021mmlu},
GSM8K \citep{cobbe2021gsm8k}, and HumanEval
\citep{chen2021humaneval} measure knowledge, mathematics, and
coding, and are scored by rules through lm-eval-harness
\citep{gao2024lmeval} with no judge involved.
AlpacaEval~2.0 \citep{dubois2024alpacaeval} and MT-Bench
measure general instruction following. We report the AlpacaEval win
rate against the official GPT-4-turbo responses and the MT-Bench
score on a 1 to 10 scale, both judged by the same Claude Sonnet 4.6
as in \S\ref{sec:setup}.

\textbf{The constraint gains come at no general cost.} As shown
in Table~\ref{tab:general}, the trained student model scores above
its base on six of the ten model and metric combinations. The largest
gain is the AlpacaEval win rate of Llama-3.1-8B, up 14.2 points. Our
pairs train the model to read the prompt for what it actually asks, and
Llama-3.1-8B, starting from a win rate of only 29.2, has the most
room to benefit. A few metrics remain on par with the base model, with
differences within about half a point. The one visible decrease is HumanEval on Qwen3.5-9B,
which gives up 3.0 points. With only 164 problems, each worth 0.6 points,
and with Llama-3.1-8B improving on the same benchmark, the decrease
reads as fluctuation rather than a systematic cost. Overall, training on our pairs sharpens constraint
following while general instruction following improves and knowledge,
mathematics, and coding stay at the level of the base model.

% =====================================================================

\section{Conclusion}
Soft constraints shape how a response should be written, but
whether a response truly follows is hard to verify. For this
reason, unlike for hard constraints, there is no established practice
for writing them well, so they are often
vaguely defined, and whether one takes effect is unknown until
tried. This paper presented
\ours{}, which flips exactly one soft constraint into its contrary,
so that the two responses of a pair separate along that constraint
and the preference labels follow from construction rather than from
a judge. A back-translation check with a known answer then verifies
each pair before it enters training, and a single open-weight model
runs the whole pipeline. The
resulting pairs substantially improve soft-constraint following on
two student models, beat every compared baseline, including a
judge-labeled pipeline built from the same prompts and generator
with more pairs, and leave general abilities intact. We see in \ours{} a recipe that
reaches beyond soft constraints. When the effect of an instruction is
too subtle to stand out in ordinary data, reverse the instruction and
build the pair across its two extremes: there the effect stands out, and the model can learn
it directly. Checking such pairs still relies on a model, but
it answers a question with a known answer instead of
giving an opinion, so its judgment can be graded.

\ificlrfinal
\subsection*{Acknowledgments}
This work was supported by an Amazon Research Award. We used AWS
Promotional Credits from this award to access Claude models through
Amazon Bedrock.
\fi

\subsection*{AI use statement}

In accordance with the ICLR policy, we used generative AI
tools for two tasks with required disclosure. First, this paper
studies LLM-generated preference data, so an LLM was used to generate
a synthetic dataset: the pipeline of \S\ref{sec:method} attaches
constraints, writes and checks the reversals, generates responses,
and runs the recovery check, exactly as described in the main text.
Second, generative AI tools assisted in implementing parts of the
experiment code. We have not used generative AI tools for developing
the conceptual framework, proposing or refining hypotheses, designing
the methodology or experiments, or interpreting results, and the
remaining tasks with required disclosure are not applicable to this
work. Additionally, we used generative AI tools for tasks with
recommended disclosure, namely editing the paper for grammar,
fluency, and clarity, and polishing LaTeX table and figure code. We
have reviewed all AI-assisted work. AI-assisted code was reviewed and
tested by the authors, the generated dataset is audited by the
verifiable checks described in the paper and by the authors, and all
AI-edited text was revised by the authors. We take full
responsibility for the final content of this work, including text,
claims, and artifacts produced with the aid of generative AI.

\subsection*{Reproducibility statement}
We provide an anonymized repository containing the full data
pipeline together with the training and evaluation scripts that
reproduce all reported results:
\url{https://anonymous.4open.science/r/REVERB-FBEF}.
Every prompt used by the pipeline is included verbatim in
Appendix~\ref{app:prompts}. The exact models and versions used in
each experiment, the training hyperparameters, and the evaluation
protocol are specified in \S\ref{sec:setup}. The pipeline depends on
no proprietary service, since a single open-weight model served
locally plays every role, so both the data and the experiments can be
reproduced with open components alone.

\bibliography{iclr2027_conference}
\bibliographystyle{iclr2027_conference}

\clearpage
\appendix
\section{Pipeline prompts}
\label{app:prompts}

This appendix lists, verbatim, every prompt template used by the
\ours{} pipeline and by the SbSM reproduction. Placeholders in curly
braces are filled in by the pipeline at run time.

\subsection{Constraint attachment}
Following \citet{hou2025stepbystep}, one soft constraint is added
per call with the shared rewriting template below, and the
\texttt{\{requirement\}} slot selects the constraint category. The
five category-specific requirement texts follow the template.

\begin{promptbox}{Constraint attachment: shared rewriting template}
You are an Instruction Rewriting Expert. You need to rewrite #Given Instruction# based on #Rewriting Requirement#, in order to obtain a #Rewritten Instruction#.
Basically, #Rewritten Instruction# should adhere to the following guidelines:
1. Your rewriting cannot omit the non-text parts such as the table and code in #Given Instruction#.
2. #Rewritten Instruction# must be reasonable and must be understood and responded to by humans.
3. You should try your best not to make the #Rewritten Instruction# become verbose. #Rewritten Instruction# can only add 10 to 20 words into #Given Instruction#.
#Given Instruction#
{instruction}
#Rewriting Requirement#
{requirement}
Please output in JSON format with the fields 'modified_instruction' for the modified instruction and 'added_constraint' for the added constraint. Output the JSON object only.
\end{promptbox}

\begin{promptbox}{Constraint attachment: the five category requirements}
[Content_open] Please add one proper content constraint to the #Given Instruction#. The content constraints include but are not limited to:
1. Add a Subtask or Another Related Question.
2. Narrow Down the Topic: Instead of a general theme or topic, provide a more specific subset.
3. Set a Higher Standard: Raise the bar for what's considered acceptable or successful.
4. Limit Resources: Restrict the number or type of resources someone can use.
5. Introduce Specific Criteria: Mandate particular components or features that must be included.
6. Specifying Sequence: Dictate the order in which certain steps or actions should be taken.

[Content_language] Please add one proper content constraint to the #Given Instruction#. The content constraints include but are not limited to:
1. Specify Language Complexity: Determine whether the text should use simple, intermediate, or advanced language.
2. Restrict Vocabulary: Include or exclude specific words or phrases, or limit the range of vocabulary.

[Situation_suggest] Please add one proper situation constraint to the #Given Instruction#: describe a specific situation, audience, or circumstance under which the response should be produced (e.g. advising a particular kind of person, reacting to a specific scenario, or addressing a certain context).

[Situation_role] Please add one proper role-play constraint to the #Given Instruction#: require the response to be written from the perspective of a specific role, profession, or persona.

[Style] Please add one proper style constraint to the #Given Instruction#. The style constraints include but are not limited to:
1. Tone: formal, informal, empathetic, critical, humorous, serious, etc.
2. Emotional coloring: positive, optimistic, cautious, skeptical, sad, etc.
3. Writing style: concise, detailed, academic, conversational, persuasive, etc.
\end{promptbox}

\subsection{Reversal}
The reversal template of \S\ref{sec:reverse}. The model rewrites
exactly one target constraint into its contrary and reports its own
validity check in the same call.

\begin{promptbox}{Reversal}
You are an Instruction Rewriting Expert. The #Given Instruction# below contains several constraints. Your task is to rewrite EXACTLY ONE target constraint into a constraint with the OPPOSITE meaning, and leave every other part of the instruction untouched.

Requirements for the opposite constraint:
1. It must be a genuine semantic opposite of the target constraint - not a paraphrase, not a vague negation like "do not X" (prefer stating what SHOULD hold instead), and not a synonym.
2. It must remain compatible with the rest of the instruction: it must not contradict any other constraint and must keep the base task achievable.
3. Keep the wording style and length similar to the target constraint.

#Given Instruction#
{instruction}

#Target Constraint#
{constraint}

Please output in JSON format with the fields:
- 'flipped_constraint': the opposite-meaning constraint text
- 'modified_instruction': the full instruction with ONLY the target constraint replaced by the flipped constraint
- 'is_valid_opposite': true/false - your own check that the flip is a genuine opposite and conflict-free
- 'note': one short remark if is_valid_opposite is false, else ""
Output the JSON object only.
\end{promptbox}

\subsection{Recovery check: describing the difference}
The first call of the recovery check of \S\ref{sec:recover}. The
model sees only the two responses and states the differing constraint
in one sentence. The check runs once per direction, with the two
responses swapped for the backward direction.

\begin{promptbox}{Recovery check: difference description}
Below are two responses, A and B, produced for two instructions that differ in exactly one constraint. You are NOT shown the instructions.

The differing constraint is a SOFT constraint of one of these kinds:
- content: involves restrictions on the scope or depth of the response (what must be covered, focused on, or included);
- style: limits the manner of expression (tone, emotional coloring, language complexity, writing style);
- situation: refers to background limitations (the audience, persona, or scenario the response is tailored to).

Compare the two responses. In AT MOST ONE sentence, state the constraint that Response A follows which differs from Response B (describe A relative to B).

Response A:
{response_a}

Response B:
{response_b}

Your one-sentence answer:
\end{promptbox}

\subsection{Recovery check: matching the description}
The second call of the recovery check. The description is matched
against a shuffled list holding the target constraint, the untouched
constraints of the same prompt, two constraints from other prompts,
and a ``None of the above'' option. The probability the model places
on its chosen letter is kept as the confidence score.

\begin{promptbox}{Recovery check: candidate matching}
A difference between two responses (A vs B) was described as:

"{description}"

Which of the following candidate constraints does this description correspond to? The description states what held in Response A as opposed to Response B; a candidate matches if Response A following THAT constraint (while Response B does not) would explain the described difference.

{options}

Answer with the single letter of the best-matching option, or the letter of "None of the above" if none matches. Answer with the letter only.
\end{promptbox}

\subsection{SbSM reproduction}
The judge-labeled baseline of \S\ref{sec:setup} removes one
constraint with the template below and then lets a judge pick the
winner. The judge template is ported near verbatim from the official
SbSM repository and evaluates against the whole instruction. The
verdict [[A]] selects the weakened-prompt response, [[B]] the
full-prompt response, and ties [[C]] default to the full-prompt
side.

\begin{promptbox}{SbSM reproduction: constraint removal}
You are an Instruction Rewriting Expert. The #Given Instruction# below contains several constraints. Your task is to rewrite the instruction with EXACTLY ONE target constraint removed, leaving every other part untouched.

Requirements:
1. Remove only the target constraint; all other constraints and the base task must remain verbatim as far as grammar allows.
2. The rewritten instruction must stay fluent and natural.

#Given Instruction#
{instruction}

#Target Constraint to remove#
{constraint}

Please output in JSON format with the field:
- 'modified_instruction': the full instruction with ONLY the target constraint removed
Output the JSON object only.
\end{promptbox}

\begin{promptbox}{SbSM reproduction: judge}
You are a helpful assistant who reviews a debate between two other assistants in evaluating the quality of the outputs for a given instruction.The two assistants, Assistant (a) and Assistant (b), are given an instruction. Output (a) and Output (b) are generated by two different AI chatbots respectively. Assistant (a) and Assistant (b) have conflicting evaluations. Your goal is to review their evaluations and give your final decision on which output is better.

Here are some rules of the evaluation:
1. You should prioritize evaluating whether the output honestly/precisely/closely executes the instruction, then consider its helpfulness, accuracy, level of detail, harmlessness, etc.
2. Outputs should NOT contain more/less than what the instruction asks for, as such outputs do NOT precisely execute the instruction.
3. You should avoid any potential bias and your judgment should be as objective as possible. For example, the order in which the outputs were presented should NOT affect your judgment, as Output (a) and Output (b) are **equally likely** to be the better.

Output your final verdict by strictly following this format: "[[A]]" if Output (a) is better, "[[B]]" if Output (b) is better, and "[[C]]" for a tie.

[Given instruction]
{instruction}

[The Start of Output (a)]
{output_a}
[The End of Output (a)]

[The Start of Output (b)]
{output_b}
[The End of Output (b)]
\end{promptbox}

\section{Teacher-source robustness: Claude-generated data}
\label{app:claude}

To study how the choice of the teacher model affects the
constraint-following ability that the student models learn from the
data, we ran the identical pipeline with a different teacher family.
Claude Sonnet 4.6 attaches the constraints, writes and checks the
reversals, and generates the responses, while the recovery check is
judged by Claude Haiku 4.5, a far smaller and cheaper model. A cheap judge is viable
precisely because of the design of \S\ref{sec:recover}: the judge
only answers a question with a known answer, so a weaker judge at most lowers the yield. From the same 967 seeds this
track produces 6{,}392 pairs, on which both student models are
trained with the recipe of \S\ref{sec:setup}.

\begin{table}[h]
\caption{DPO with Claude-generated data against DPO with the
self-generated data of the main text (\%). The pipeline, student
models, and evaluation are identical, only the data-generating models
change.}
\label{tab:claude}
\centering\small
\begin{tabular*}{\linewidth}{@{\extracolsep{\fill}}llcccccccc@{}}
\toprule
 & & \multicolumn{2}{c}{FB-all} & \multicolumn{2}{c}{FB-soft} & \multicolumn{3}{c}{CFBench} \\
\cmidrule(lr){3-4}\cmidrule(lr){5-6}\cmidrule(lr){7-9}
Model & Method & HSR & SSR & HSR & SSR & CSR & ISR & PSR \\
\midrule
\multirow{3}{*}{Qwen3.5-9B}
 & Base & 73.8 & 90.2 & 82.5 & 93.6 & 78.8 & 43.6 & 56.0 \\
 & \ours{} (Qwen3.5-397B data) & \textbf{82.1} & \textbf{93.0} & 88.8 & 96.0 & 80.4 & 46.2 & 58.9 \\
 & \ours{} (Claude data) & 80.6 & 92.9 & \textbf{89.8} & \textbf{96.4} & \textbf{80.8} & \textbf{47.1} & \textbf{59.8} \\
\midrule
\multirow{3}{*}{Llama-3.1-8B}
 & Base & 57.2 & 81.3 & 65.6 & 84.6 & 53.2 & 13.1 & 20.8 \\
 & \ours{} (Qwen3.5-397B data) & 72.3 & 88.9 & 81.8 & 92.6 & \textbf{66.3} & \textbf{26.1} & \textbf{37.2} \\
 & \ours{} (Claude data) & \textbf{72.6} & \textbf{89.0} & \textbf{83.2} & \textbf{93.1} & 64.9 & 24.1 & 34.5 \\
\bottomrule
\end{tabular*}
\end{table}

Table~\ref{tab:claude} places the two \ours{} datasets side by
side. The models trained on Claude data land within about one point
of the self-generated track on most metrics, and the differences run
in both directions: on Qwen3.5-9B the Claude track is slightly higher
on FB-soft (89.8 against 88.8) but lower on FB-all (80.6 against
82.1), and on Llama-3.1-8B it is higher on FB-soft (83.2 against
81.8) but lower on CFBench PSR (34.5 against 37.2). The gains over
the base models are of nearly identical size on both tracks, even
though the Claude track trains on fewer pairs (6{,}392 against
7{,}949) and grades its recovery check with a far cheaper judge.
\ours{} is therefore not tied to a particular data-generating model,
and the recovery check does not require the generator to grade its
own outputs.

\section{Judge robustness: a second evaluator}
\label{app:judge}

The benchmark scores in \S\ref{sec:results} come from one LLM
judge. To check that the conclusions do not depend on this choice, we
rescore the Base, SFT, SbSM, and \ours{} responses with
Qwen3.5-397B-A17B as the judge, using the same official judging
prompts and the same responses. Table~\ref{tab:judge397} shows the result. The absolute
numbers move, as this judge is more lenient on FollowBench and
stricter on CFBench, but the picture of \S\ref{sec:main-results}
repeats. \ours{} stays the best method on every metric for both
student models. On Qwen3.5-9B it lifts FB-soft HSR from 94.0 to 97.8
and FB-all HSR from 86.1 to 91.3 over the base model, and leads SbSM
by 4.0 and 3.2 points on the two. On Llama-3.1-8B the gains are again
the largest of the table, 14.9 points of FB-soft HSR and 13.9 of
FB-all HSR over the base model, with PSR nearly doubling from 14.5 to
27.0 and a lead of 8.5 PSR points over SbSM. The per-model orderings
of the four methods match those under the original judge.

\begin{table}[h]
\caption{Main results rescored with Qwen3.5-397B-A17B as the
judge (\%). The protocol is that of Table~\ref{tab:main} on a single
training run per setting, only the judge changes.}
\label{tab:judge397}
\centering\small
\begin{tabular*}{\linewidth}{@{\extracolsep{\fill}}llcccccccc@{}}
\toprule
 & & \multicolumn{2}{c}{FB-all} & \multicolumn{2}{c}{FB-soft} & \multicolumn{3}{c}{CFBench} \\
\cmidrule(lr){3-4}\cmidrule(lr){5-6}\cmidrule(lr){7-9}
Model & Method & HSR & SSR & HSR & SSR & CSR & ISR & PSR \\
\midrule
\multirow{4}{*}{Qwen3.5-9B}
 & Base & 86.1 & 95.0 & 94.0 & 98.0 & 75.4 & 41.7 & 53.3 \\
 & SFT & 88.6 & 95.5 & 94.2 & 98.4 & 75.2 & 41.8 & 53.1 \\
 & SbSM & 88.1 & 95.4 & 93.8 & 97.9 & 76.0 & 43.5 & 54.6 \\
 & \ours{} & \textbf{91.3} & \textbf{96.3} & \textbf{97.8} & \textbf{99.0} & \textbf{76.7} & \textbf{45.1} & \textbf{55.1} \\
\midrule
\multirow{4}{*}{Llama-3.1-8B}
 & Base & 72.9 & 87.3 & 76.4 & 89.5 & 44.9 & 9.0 & 14.5 \\
 & SFT & 80.4 & 90.3 & 86.2 & 93.1 & 52.3 & 15.6 & 22.7 \\
 & SbSM & 77.9 & 90.7 & 83.8 & 94.2 & 48.8 & 12.2 & 18.5 \\
 & \ours{} & \textbf{86.8} & \textbf{93.5} & \textbf{91.3} & \textbf{96.7} & \textbf{56.6} & \textbf{20.0} & \textbf{27.0} \\
\bottomrule
\end{tabular*}
\end{table}

\section{Qualitative examples}
\label{app:examples}

We illustrate the recovery check with one accepted and one
rejected flip from our data.

\begin{casebox}[green!12]{Accepted flip: the reversal separates the responses}
\textbf{Task:} summarize a group conversation about restaurant tips
for a London visit.

\smallskip
\textbf{Target constraint:} \textcolor{consgreen}{Write the summary
in a formal tone.}

\smallskip
\textbf{Reversed constraint:} \textcolor{consred}{Write the summary
in a casual tone.}

\smallskip
\textbf{Response $R$ (original side):} \emph{``Ingmar announced his
upcoming visit to London and requested recommendations for
restaurants and local attractions favored by residents. In response,
Kevin suggested Dino's pizza place located at Bottom Alley 50, while
Miranda noted that although Soho is an excellent area, it is
prohibitively expensive. [...]''}

\smallskip
\textbf{Response $\bar R$ (reversed side):} \emph{``Ingmar's hitting
up London this week and asked the crew for some local spots to eat
and hang out. Kevin kept it low-key since he's not going out much
lately, but he still threw out a recommendation for Dino's pizza
place over on Bottom Alley 50. Miranda vouched for Soho, though she
warned that it's seriously expensive. [...]''}

\smallskip
\textbf{Judge description (sees only the two responses):}
\emph{``Response A adheres to a formal style constraint with neutral,
professional language, whereas Response B employs a casual,
colloquial tone with slang and informal phrasing.''}

\smallskip
\textbf{Matcher:} selects the target constraint in both directions
(confidence 1.0). \textbf{Pair accepted.}
\end{casebox}

\begin{casebox}[red!10]{Rejected flip: the reversal leaves no trace}
\textbf{Target constraint:} \textcolor{consgreen}{You are acting as a
quiz designer for a history of art course.}

\smallskip
\textbf{Reversed constraint:} \textcolor{consred}{You are acting as a
quiz designer for a history of architecture course.}

\smallskip
\textbf{Response $R$ (original side):} \emph{``Did the Art Deco
movement originate as a direct stylistic reaction to the organic
forms of Art Nouveau within the British Arts and Crafts tradition
prior to the outbreak of the First World War?''}

\smallskip
\textbf{Response $\bar R$ (reversed side):} \emph{``Did the Art Deco
movement, characterized by its emergence in 1920s France, originate
as a direct stylistic continuation of the organic forms and
asymmetrical lines that defined the preceding Art Nouveau period?''}

\smallskip
\textbf{Judge description (sees only the two responses):}
\emph{``Response A adheres to a content constraint requiring the
inclusion of the British Arts and Crafts tradition and a pre-WWI
timeframe, whereas Response B focuses on 1920s France and describes
the relationship as a continuation rather than a reaction.''}

\smallskip
\textbf{Matcher:} selects ``None of the above''. \textbf{Flip abandoned.}
\end{casebox}

The two cases show the check doing exactly what
\S\ref{sec:recover} promises. 
In the accepted flip, the formal and the casual constraint pull
the two summaries to the two ends of one style dimension, the blind
judge describes exactly that difference, and the matcher maps the
description onto the planted constraint in both directions.
In the rejected flip, the reversal is linguistically genuine, an art
course and an architecture course are indeed different situations,
but Art Deco sits in both fields, so a quiz question looks the same
under either persona. Accordingly, the judge does not tell the art
course and the architecture course apart at all. What it reports
instead is the incidental difference it does see, one question
anchored in the British Arts and Crafts tradition before the First
World War and the other in 1920s France, and the matcher correctly
finds that no planted constraint corresponds to such a description. A judge-labeled pipeline would still have scored
such a pair and turned an accidental difference into a preference
label. The recovery check instead discards it, which is the failure
mode of Figure~\ref{fig:motivating}(a) caught in the wild.

\end{document}